# FROM RAW TEXT TO UNIVERSAL DEPENDENCIES REVISITED: MONOLINGUAL VERSUS MULTILINGUAL MODELS USING PARAMETER-EFFICIENT TRAINING

TIBERIU BOROȘ, RADU GABRIEL CHIVEREANU

*Research Institute for Artificial Intelligence “Mihai Drăgănescu”, Romanian Academy*

tibi@racai.ro, radu.chivereanu@racai.ro

## Abstract

This paper revisits raw text processing to Universal Dependencies (UD) by evaluating DeBERTa-v3-large combined with parameter-efficient fine-tuning (PEFT). We implement an end-to-end pipeline, featuring a custom tokenizer, POS tagger, lemmatizer, and a biaffine dependency parser-enhanced by adapter modules. We investigate two core questions: (1) how effectively DeBERTa-v3-large performs with adapters on monolingual UD treebanks, and (2) whether adapter-based tuning enables unconditioned, fully automated language identification and cross-lingual annotation. While frameworks like Trankit lack DeBERTa-v3 integration and systems like Udify rely on full parameter fine-tuning, our modular architecture isolates task- and language-specific representations within frozen base models. Empirical results on UD benchmarks show that adapter-tuned DeBERTa-v3-large yields strong monolingual accuracy across all processing stages while providing an efficient, scalable structure for multilingual transfer.

## 1 Introduction

End-to-end processing from raw text to Universal Dependencies (UD) (Nivre et al., 2020) requires tight integration between **text segmentation, morphological tagging, lemmatization, and syntactic parsing**. While classic end-to-end neural architectures like NLP-Cube (Boros¸ et al., 2018) and UDPipe (Straka et al., 2016) established robust pipeline models using recurrent backbones, the emergence of large pre-trained transformer language models fundamentally shifted the state of the art. Modern frameworks such as Udify (Kondratyuk and Straka, 2019) and Trankit (Van Nguyen et al., 2021) leverage dense multilingual representations, primarily mBERT (Devlin et al., 2019) and XLM-RoBERTa (Conneau et al., 2020), to improve text processing and parsing metrics across diverse treebanks.

However, existing approaches present two architectural bottlenecks. First, toolkits relying on full parameter fine-tuning (e.g., Udify) suffer from parameter bloat, requiring large model checkpoints for every target language or tree-bank flavor. Second, mainstream pipeline frameworks remain tied to older trans former backbones. Models like Trankit have not systematically integrated newer encoder architectures such as DeBERTa-v3 (He et al., 2021), which pairs disentangled attention mechanisms with ELECTRA-style (Clark et al., 2020) replaced token detection to achieve superior representation efficiency.

Parameter-efficient fine-tuning (PEFT) via adapters (Houlsby et al., 2019; Pfeiffer et al., 2020a) offers an appealing compromise: freezing the underlying core backbone while training compact bottleneck layers. While adapters have proven effective for isolated downstream tasks, their capability to handle unconditioned, end-to-end raw text processing, where language identification, tokenization, morphological tagging, and dependency parsing occur automatically without explicit language conditioning, remains insufficiently explored.

In this work, we revisit end-to-end UD processing by introducing a modular, adapter-based framework built over a DeBERTa-v3-large backbone. Our pipeline integrates a custom neural tokenizer, a morphological POS tagger, a lemmatizer, and a dependency parser based on the bi-affine attention introduced in Dozat et al. (2017). By freezing the primary DeBERTa-v3 encoder and injecting lightweight PEFT adapter modules across processing heads, we isolate task- and language-specific representations within a small fraction of the total parameter space.

Specifically, we formulate and address two fundamental research questions:

1. **RQ1 (Monolingual Backbone Efficiency)**: How effectively does a frozen DeBERTa-v3-large model equipped with PEFT adapters perform across standard monolingual UD treebanks compared to fully fine-tuned alternatives?
2. **RQ2 (Unconditioned Cross-Lingual Transfer)**: Can adapter-based models reliably execute automatic language identification and cross-lingual annotation without explicitly knowing the language a priori?

Through empirical evaluation on the Universal Dependencies benchmarks, we show that adapter-tuned DeBERTa-v3-large provides a highly efficient, modular framework for syntactic analysis, delivering strong monolingual performance while keeping the core encoder frozen for scalable cross-lingual transfer.

The models and libraries that we developed are freely available as part of the **Basic Operations for Raw-text Grammar (BORG) Project**[1] and distributed under the Apache 2.0 License. End-to-end pipelines are also available using the Transformers Library and Huggingface[2].

# 2 Related Work

## 2.1 End-to-End Syntactic Pipelines

Early neural pipelines for raw text processing relied primarily on task-specific recurrent neural networks (RNNs), specifically Bidirectional LSTMs. In systems like UDPipe (Straka et al., 2016), NLP-Cube (Boros¸ et al., 2018) and Rodna (Ion, 2022; Irimia et al., 2026) tokenization, POS tagging, lemmatization, and dependency parsing were carried out by specialized models and architectures coupled sequentially within unified pipelines. While effective, these early architectures suffered from error propagation across pipeline stages (e.g. the parser relied on POS tagging to deliver the output, but runtime POS tagging is never perfect) and were severely bottlenecked by the limited capacity of static embeddings. Also, because they were trained only on a specific treebank, they were biased toward a specific text genre and were poised by limited generalization capabilities.

Not least, the richness and variability in writing styles, grapheme inventory and general text orthography across different languages, rendered the use of the same model architecture across all treebanks suboptimal. Thus, a common strategy of SOTA systems was to switch between architectures or to rely on different optimization parameters between different treebanks, making the training process cumbersome. The emergence of pre-trained language models shifted the pipeline paradigm towards transformer-based feature extractors. These new models take the advantage of unsupervised learning on large datasets and use the pretrained transformer backbone to extract grammatical, semantic, and morphological features in a unified manner across languages and treebanks. Udify (Kondratyuk and Straka, 2019) introduced a single, monolithic multilingual model and training strategy, capable of fine-tuning mBERT across all Universal Dependencies datasets simultaneously.

[1] https://github.com/racai-ai/borg-nlp

[2] https://huggingface.co/racai/borg/

More recently, Trankit (Van Nguyen et al., 2021) established state-of-the-art performance across treebanks by combining an XLM-RoBERTa backbone with task-specific classifier heads. However, Trankit maintains separate fine-tuned adapter instances for individual languages, leading to high storage requirements and rigid parameter allocation.

## 2.2 Advanced Transformers Backbones

Modern encoder architectures and training strategies are focused on refining token attention and pretraining objectives with the primary purpose of improving the quality of token embeddings and downstream task performance.

DeBERTa-v3 (He et al., 2021) introduces disentangled attention, representing words using separate content and position vectors. Also, it replaces traditional Masked Language Modeling (MLM) with ELECTRA-style Replaced Token Detection (RTD) (Clark et al., 2020) paired with gradient-disentangled embedding sharing. While DeBERTa-v3 has consistently outperformed BERT and RoBERTa on classification and sequence labeling tasks, its utility as a shared feature extractor for full end-to-end UD parsing remains largely unexamined.

## 2.3 Parameter-Efficient Fine-Tuning and Cross-Lingual Transfer

Parameter-Efficient Fine-Tuning (PEFT) frameworks, such as bottleneck adapters (Houlsby et al., 2019) and MAD-X (Pfeiffer et al., 2020b), address training efficiency by inserting and tuning small layers into a frozen base model. In parsing, adapters have been previously used to decouple language representations (frozen model) from task-specific knowledge (trainable layers). This enables transition between languages and treebank flavours by swapping the pretrained small layers (Pfeiffer et al., 2020a; Van Nguyen et al., 2021).

The caveat is that existing PEFT approaches in dependency parsing don’t fully support cross-lingual processing, in the sense that they require specialized adapters for each language/treebank. Additionally, automatic language switching is not an option, having to manually select the appropriate adapter during inference. Our work extends this topic of research **by evaluating whether an adapter-equipped DeBERTa-v3-large backbone can execute fully unconditioned end-to-end processing, performing automatic language identification, text segmentation, morphological tagging, and dependency parsing** without explicit language conditioning at test time

## 2.4 Universal Dependencies and Linguistic Annotations

In recent years, the Universal Dependencies (UD) framework has established itself as the de facto international benchmark for cross-lingual syntactic parsing and morphological analysis. Because it provides a consistent evaluation methodology across dozens of typologically diverse languages, evaluating models on UD treebanks offers a standardized, transparent metric for benchmarking novel neural architectures against state-of-the-art (SOTA) multilingual systems.

A primary strength of the UD framework is its unified annotation schema and universal tagsets, which enable seamless cross-lingual transfer and joint multi-task learning without language-specific structural redesigns. To process textual streams within this framework, UD formalizes distinct structural levels:

- **Tokens vs. Words:** A *token* represents a contiguous string of surface characters delimited by whitespace or punctuation as appearing in raw text. Conversely, a *word* is the underlying syntactic unit that receives part-of-speech tags and participates in dependency relations.
- **Multi-Word Tokens (MWTs):** In many languages, a single orthographic surface token corresponds to multiple distinct syntactic words due to cliticization or contraction. For example, (a) the French surface token *“C’est”* represents a Multi-Word Token that must be expanded into two separate syntactic words: the pronoun *“Ce”* and the verb *“est”*; (b) in German (GSD flavor), the token *“im”* must be expanded into *“in”* and *“dem”*. A complete UD pipeline must accurately identify and split MWTs to maintain structural integrity downstream. The rest of the parsing, tagging, and lemmatization is carried out only for the expanded words, not the original tokens:

```
6-7   im    _   _    _    _                             _ _       _         _
6     in    in  ADP  APPR _                             8 case    _         _
7     dem   der DET  ART  Case=Dat|Definite=Def|Gend... 8 det     _         _

19-20 don’t _   _    _    _                             _  _      _         _
19    do    do  AUX  VBP  Mood=Ind|Number=Sing|P...     21 aux    21:aux    _
20    n’t   not PART RB   Polarity=Neg                  21 advmod 21:advmod _
```

Furthermore, UD defines standardized morphological feature representations, lemmatization specifications, and syntactic dependency structures across all supported languages:

- **UPOS (Universal Part-of-Speech Tags):** A fixed coarse-grained tagset consisting of 17 universal categories (e.g., `NOUN, VERB, ADJ`) that apply consistently across all languages to facilitate crosslingual generalization.
- **XPOS (Language-Specific POS Tags):** Fine-grained part-of-speech tags tailored to the grammatical nuances and traditional linguistic descriptions of a specific language or treebank (e.g., distinguishing specific verb tenses or nominal declension classes).
- **UFEATS (Universal Morphological Features):** A standardized set of key-value morphological attributes (e.g., `Gender=Masc|Number=Sing|Person=3`) that provide fine-grained grammatical characterization while remaining cross-linguistically interpretable.
- **Lemmatization:** The CoNLL-U format explicitly incorporates a canonical base form (lemma) for every expanded syntactic word (e.g., *“dem” → “der”*), allowing pipelines to evaluate joint lemmatization alongside tagging and parsing.
- **Head and DepRel (Dependency Labels):** Syntactic structure is modeled as a directed dependency graph where each word points to a single governor or parent word (**Head**), specified by its 1-based index in the sentence (or 0 for the root predicate). The edge connecting a head to its dependent is labeled with a **DepRel** (Dependency Relation), chosen from a standardized cross-lingual set of functional categories (e.g., `nsubj, obj, amod, advmod`).
- **Extensibility and Custom Annotations:** The CoNLL-U specification includes dedicated fields (such as DEPS and MISC) designed to hold arbitrary key-value metadata. This flexibility allows the format to natively support auxiliary downstream signals, such as Named Entity Recognition (NER) tags, semantic role labels, or coreference annotations, within the same unified representation.

## 3 System Architecture

We propose a multi-task neural architecture built over a DeBERTa-v3-large backbone, that converts raw input text into Universal Dependencies (UD). Following the success of Trankit, we employ parameter efficient specialization without full fine-tuning, by injecting bottleneck adapter modules into the encoder layers and by appending task-specific neural heads for each pipeline task: text segmentation/tokenization, morphological tagging, lemmatization, and dependency parsing.

Figure 1 provides an overview of our approach: each task has a specialized set of adapters and heads, which is computed during the training process. There are no dependencies between the tasks, making it possible to train the tokenizer, parser, tagger and lemmatizer.

At runtime, the first step is tokenization. After this, all other tasks can work in parallel, because there are no explicit or implicit dependencies between them. This mitigates the error carousel, since an error generated by say the tagger or lemmatizer will not have any impact on the parser, something that classical parsing approaches struggled with.

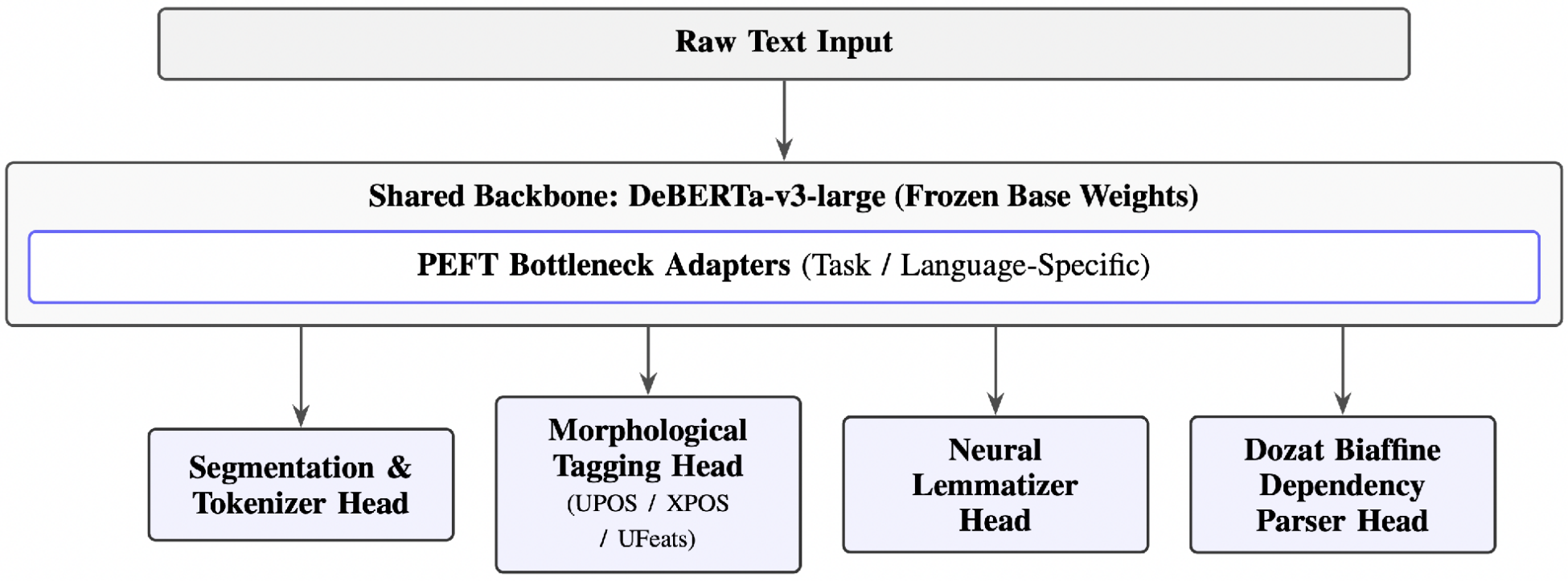

Figure 1: Overview of the proposed end-to-end UD processing system built on top of a frozen DeBERTaV3-large backbone with task and language adapters.

**Note**: In the SentencePiece Tokenization strategy employed by Deberta, a single word can span multiple tokens. The Encoder will produce embeddings for each individual token, but for each word we poll the embedding of the first token for our downstream tasks. Figure 2 graphically ilustrates this for the sentence “*Acesta este un exemplu.*” (en. “*This is an example.*”).

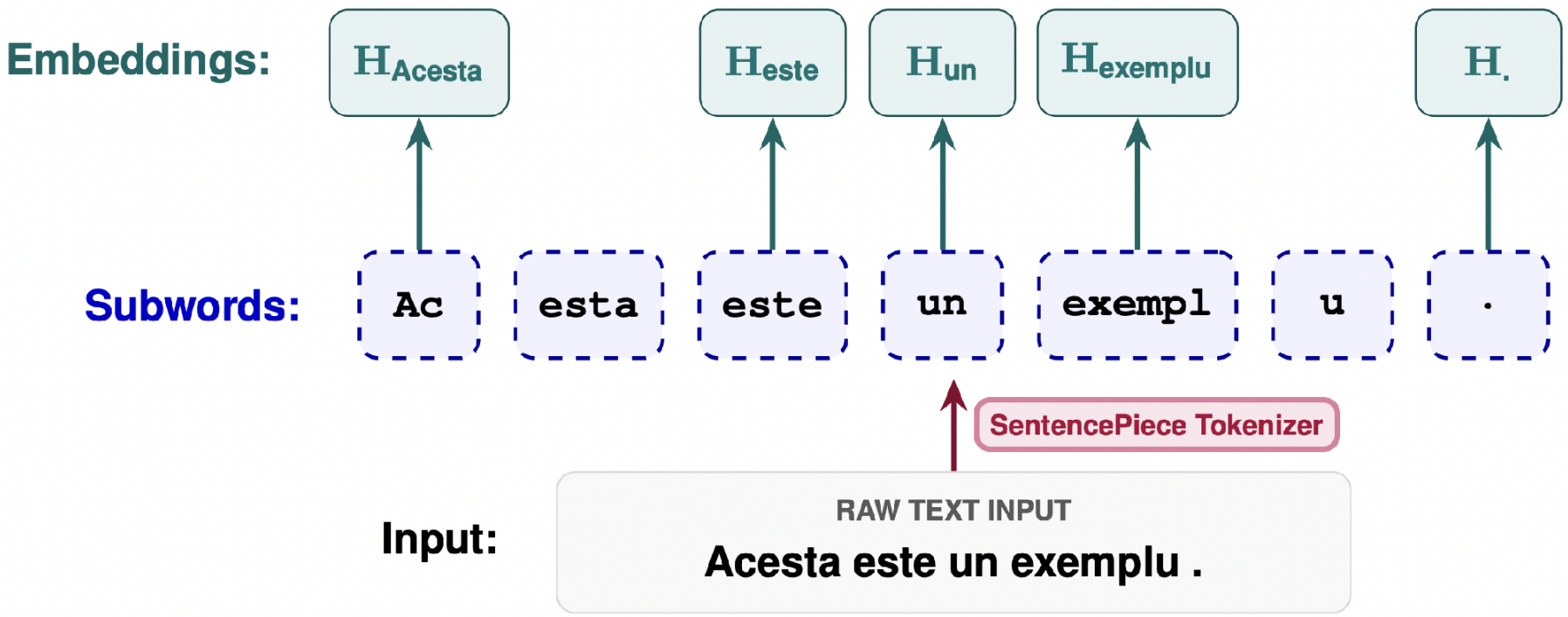

Figure 2: Subword tokenization via SentencePiece and pooling of the first subword embedding into word-lever representation $H_w$

### 3.1 Backbone and Adapter Integration

The core encoder consists of a pre-trained DeBERTa-v3-large model with disentangled attention mechanisms and relative positional encodings. All base model weights $\Theta_{\text{base}}$ remain strictly frozen throughout training.

For parameter efficiency, we inject low-rank bottleneck adapter modules $\Theta_{\text{adapter}}$ after the multi-head self-attention and feed-forward layers at each transformer block $l$. This adapter works by projecting the input into a low-dimensional space, applying a non-linear activation function and projecting this representation back to the original dimension, followed by a layer-normalization operation:

$$h_l' = LayerNorm\left(h_l + f\left(h_l W_{down}\right) W_{up}\right) \tag{1}$$

where $W_{down} \in R^{d \times r}$ projects the hidden state $d$ down to a bottleneck dimension $r (r \ll d)$, $f(\bullet)$ is a non-linear activation function (*GeLU*), and $W_{down} \in R^{r \times d}$ restores the original representation dimension.

### 3.2 Joint Token Segmentation and Sentence Splitting

We perform joint token segmentation, multiword-token (MWT) detection and sentence splitting (see Figure 3). We use the DeBERTa-v3 frozen backbone to obtain the hidden representation for each token yielded by the default tokenizer ($h_1, h_2 ... h_n$). Next, we train two classification heads in parallel, one for token and sentence boundary and another to detect multi-word-tokens.

**MWT expansion** is carried out by a dedicated sequence to sequence model. The system is implemented using a standard Bidirectional Long-short-term-memory (LSTM) encoder and a LSTM decoder with teacher forcing and attention over the encoder states. The model is trained and applied only on the MWT tokens detected during tokenization. Our experiments showed that language conditioning is not required in the expansion process, thus we are not using Deberta for this task.

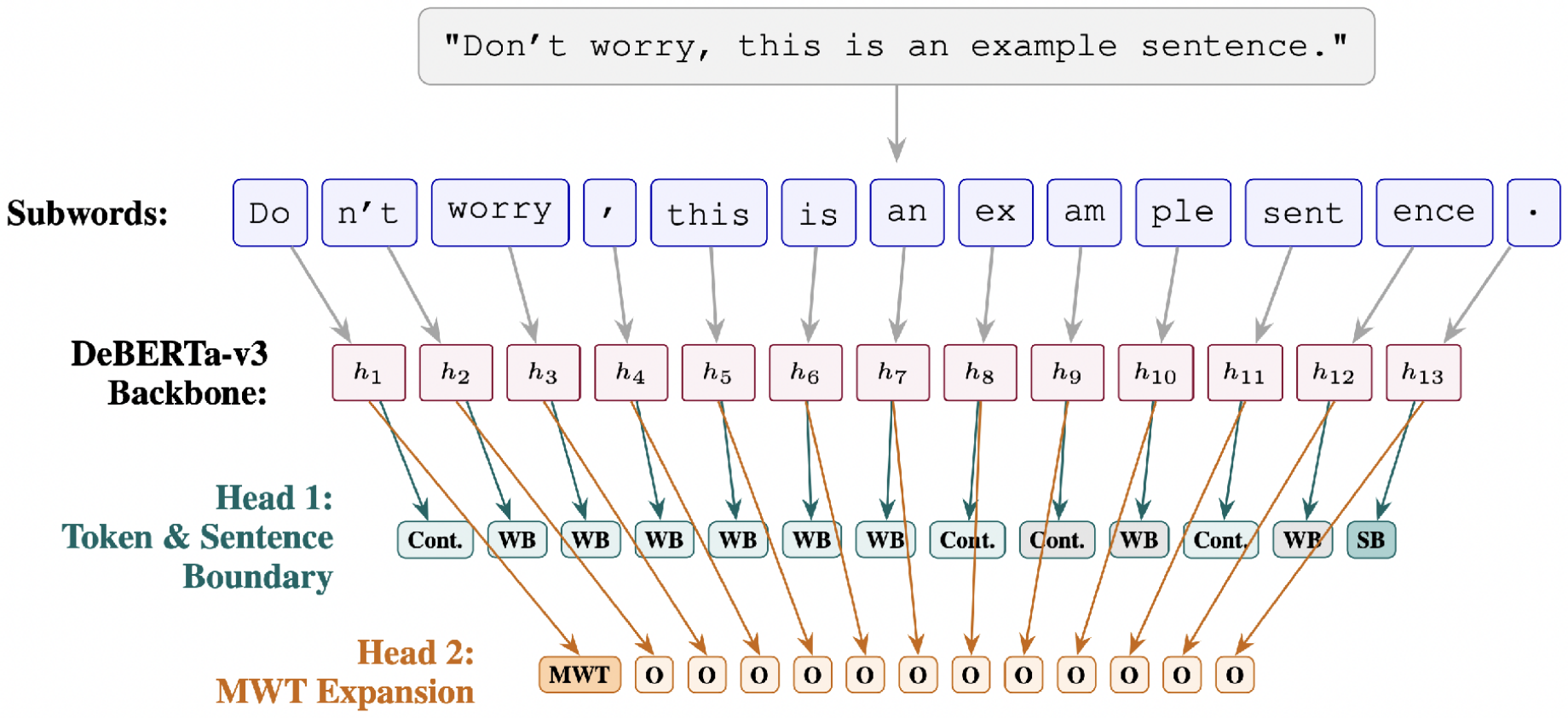

Figure 3: Parallel multi-head tokenizer architecture operating over DeBERTa subword representations. Head 1 independently predicts word boundaries (WB), subword continuations (Cont.), and sentence boundaries (SB). Head 2 operates in parallel over hi to identify Multi-Word Token (MWT) expansion targets.

### 3.3 Morphological Tagging and Lemmatization

Morphological analysis is cast as a multi-task sequence labeling and transformation problem over word representations $H_W$:

**POS Tagging**: Three dense classification heads Hupos, Hupos and Hfeats are used to predict universal POS tags (UPOS), language-specific POS tags (XPOS), and universal morphological features (UFeats), using the last output layer of the BERT model ($H_w$) (equations 2, 3 and 4):

$$y_{upos} = Softmax\left(w_{upos} H_w + b_{upos}\right) \tag{2}$$

$$y_{xpos} = Softmax\left(w_{xpos} H_w + b_{xpos}\right) \tag{3}$$

$$y_{ufeats} = Softmax\left(w_{ufeats} H_w + b_{feats}\right) \tag{4}$$

**Lemmatization**: To address rich inflectional morphology and out-of-vocabulary variations across typologically diverse treebanks, the lemmatizer is designed as a character-level sequence-to-sequence encoder-decoder network operating over word representations extracted from the frozen DeBERTa-v3 backbone. The encoder comprises a bidirectional Long Short-Term Memory (BiLSTM) network that processes the character sequence of a surface word, while the decoder consists of a unidirectional LSTM equipped with Bahdanau-style attention (Bahdanau et al., 2014) over all hidden states of the BiLSTM encoder. To achieve language-agnostic lemmatization and condition character generation on contextual semantics, the word-level embedding $H_w \in R^d$ obtained from DeBERTa-v3 is concatenated directly to the input embedding of each individual character before feeding it into the BiLSTM encoder. Formally, for a surface character sequence $c_1, c_2, . . . , c_M$, the input representation $x_i$ at character step $i$ is formulated as $x_i = \left[E_{char} \oplus H_w\right]$, where $E_{char}$ represents a trainable character lookup table and $\oplus$ denotes vector concatenation. During training, the unidirectional decoder employs teacher forcing, consuming ground-truth target lemma characters at step $t-1$ alongside the context vector computed via attention over the encoder states to generate character $t$. While conditioning the decoder hidden state directly on the transformer contextual vector presents an alternative conditioning strategy, we leave empirical exploration of decoder-side injection to future work. The complete character-level sequence-to-sequence flow is illustrated in Figure 4.

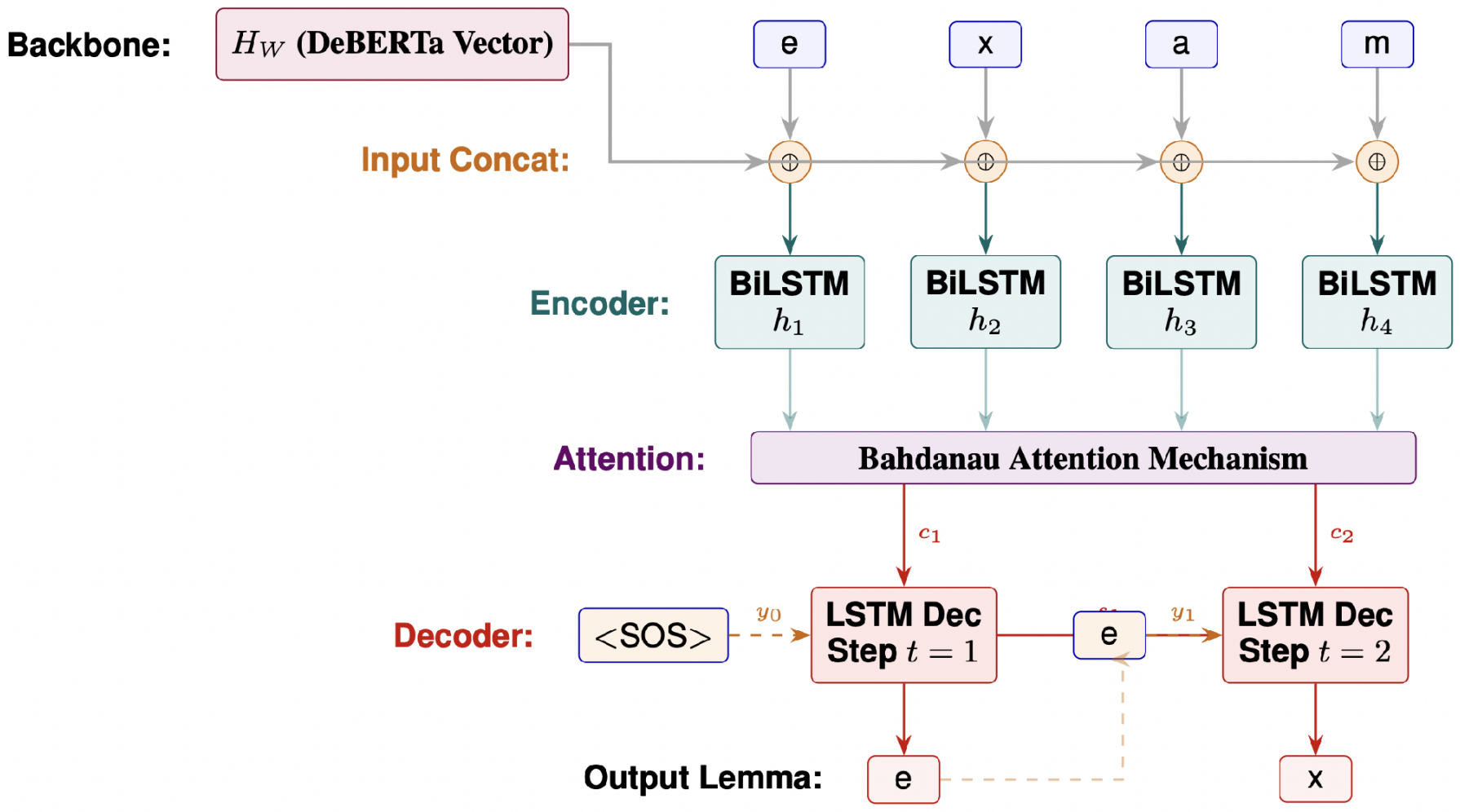

Figure 4: Architecture of the character-level neural lemmatizer. Contextual word embedding $H_W$ is concatenated ($\oplus$) to surface character vectors before entering the BiLSTM encoder. A unidirectional LSTM decoder generates lemma characters using Bahdanau attention and Teacher Forcing ($y_{t-1}$, dashed lines)

## 3.4 Dependency Parser (Dozat Biaffine Attention

Syntactic structures are predicted using Stanford’s Dozat and Manning biaffine attention mechanism applied to $H_W$.

First, word representations are passed through four specialized Multi-Layer Perceptrons (MLPs) to produce head and dependent representations for edge selection (*arc*) (Equation 5) and relation classification (*rel*) (Equation 6):

$$h_i^{(arc-head)} = MLP_{arc-head}\left(h_i\right), h_i^{(arc-dep)} = MLP_{arc-dep}\left(h_i\right) \tag{5}$$

$$h_i^{(rel-head)} = MLP_{rel-head}\left(h_i\right), h_i^{(rel-dep)} = MLP_{rel-dep}\left(h_i\right) \tag{6}$$

The score $S_{i,j}^{(arc)}$ for a directed edge between head word i and dependent word j is computed via a biaffine transformation:

$$S_{i,j}^{(arc)} = \left(h_i^{(arc-head)}\right)^T U_{arc} h_j^{(arc-dep)} + W_{arc} h_i^{(arc-head)} + b_{arc} \tag{7}$$

where $U_{arc}$ is a weight tensor and $W_{arc}$ is a projection matrix. During inference, we use a greedy algorithm to generate the well-formed dependency trees. The algorithm works by sorting the edges from highest to lowest-scoring and then walking through them and only adding an edge if it does not introduce a cycle. **Though suboptimal when compared to Chu Liu Edmonds, this algorithm actually increases the unlabelled attachment score (UAS), the intuition being that it favours** **edges that the model is confident about, rather than generating a higher scoring, but overall less confident tree configuration**.

For predicted arcs, the relation label score vector $S_{i,j}^{(rel)}$ across UD relations is calculated as:

$$S_{i,j}^{(rel)} = \left(h_i^{(rel-head)}\right)^T U_{rel} h_j^{(rel-dep)} + W_{rel}\left(h_i^{(rel-head)} \oplus h_j^{(rel-dep)}\right) + b_{rel} \tag{8}$$

Table 1: Performance on the test treebanks of Universal Dependencies v2.18. Udify results are reported using gold standard tokenization, since they don’t support end-to-end tokenization and sentence splitting. The `no-tok` variant means the results are reported using a dedicated tokenizer.

| Tbnks | System | Toks. | Sents. | Wrds. | UPOS | XPOS | Feats. | Lemm | UAS | LAS |
|---|---|---|---|---|---|---|---|---|---|---|
| ar-padt | Trankit[large] | 99.95 | **96.79** | **99.39** | **96.80** | **94.93** | **94.99** | 94.92 | **89.74** | **85.98** |
| | Trankit[base] | 99.93 | 96.59 | 99.22 | 96.31 | 94.08 | 94.28 | 94.65 | 88.39 | 84.68 |
| | Stanza | **99.98** | 80.43 | 97.88 | 94.89 | 91.75 | 91.86 | 93.27 | 83.27 | 79.33 |
| | UDPipe | **99.98** | 82.09 | 94.58 | 90.36 | 84.00 | 84.16 | 88.46 | 72.67 | 68.14 |
| | DeBERTa-v3-dedicated (ours) | 99.96 | 77.10 | 99.27 | 96.22 | 93.60 | 93.70 | **95.96** | 86.92 | 83.17 |
| | DeBERTa-v3-monolithic-no-tok (ours) | 99.96 | 77.10 | 99.27 | 95.18 | - | 90.18 | 74.50 | 86.19 | 82.33 |
| | DeBERTa-v3-monolithic (ours) | 99.99 | 74.51 | 99.90 | 95.12 | - | 90.75 | 74.51 | 85.33 | 81.53 |
| zh-gsd | Trankit[large] | **97.75** | 99.40 | **97.7**5 | **95.13** | **94.94** | **97.28** | **97.75** | **87.38** | **84.82** |
| | Trankit[base] | 97.01 | **99.70** | 97.01 | 94.21 | 94.02 | 96.59 | 97.01 | 85.19 | 82.54 |
| | Stanza | 92.83 | 98.80 | 92.83 | 89.12 | 88.93 | 92.11 | 92.83 | 72.88 | 69.82 |
| | UDPipe | 90.27 | 99.10 | 90.27 | 84.13 | 84.04 | 89.05 | 90.26 | 61.60 | 57.81 |
| | DeBERTa-v3-dedicated (ours) | 96.67 | 98.80 | 96.67 | 93.24 | 93.21 | 96.08 | 96.67 | 83.75 | 80.68 |
| | DeBERTa-v3-monolithic-no-tok (ours) | 96.67 | 98.80 | 96.67 | 90.87 | - | 95.39 | 64.98 | 85.59 | 82.39 |
| | DeBERTa-v3-monolithic (ours) | 96.02 | **99.70** | 96.02 | 90.66 | - | 95.01 | 64.76 | 82.07 | 79.01 |
| en-ewt | Udify | * | * | * | 95.72 | 95.30 | 96.01 | 97.02 | 89.10 | 86.70 |
| | Trankit[large] | 98.67 | 90.49 | 98.67 | 96.65 | 96.47 | 96.75 | 97.25 | 91.29 | 89.40 |
| | Trankit[base] | 98.48 | 88.35 | 98.48 | 95.95 | 95.71 | 96.26 | 96.84 | 90.14 | 87.96 |
| | Stanza | 99.01 | 81.13 | 99.01 | 95.40 | 95.12 | 96.11 | 97.21 | 86.22 | 83.59 |
| | UDPipe | 98.90 | 77.40 | 98.90 | 93.26 | 92.75 | 94.23 | 95.45 | 80.22 | 77.03 |
| | DeBERTa-v3-dedicated (ours) | **99.70** | **91.17** | **99.55** | **97.97** | **97.64** | **98.27** | **98.02** | **94.08** | **92.64** |
| | DeBERTa-v3-monolithic-no-tok (ours) | **99.70** | **91.17** | **99.55** | 96.79 | - | 92.86 | **98.02** | 92.94 | 90.85 |
| | DeBERTa-v3-monolithic (ours) | 99.66 | 89.47 | 99.53 | 96.76 | - | 92.96 | 98.01 | 92.67 | 90.60 |
| fr-gsd | Udify | * | * | * | 96.80 | 96.50 | 96.10 | 97.10 | 91.80 | 89.40 |
| | Trankit[large] | 99.77 | **98.80** | 99.72 | 97.89 | - | 97.34 | 97.90 | 94.97 | 93.37 |
| | Trankit[base] | 99.70 | 96.63 | 99.66 | 97.85 | - | 97.16 | 97.80 | 94.00 | 92.34 |
| | Stanza | 99.68 | 94.92 | 99.48 | 97.30 | 96.72 | - | 97.64 | 91.38 | 89.05 |
| | UDPipe | 99.68 | 93.59 | 98.81 | 95.85 | 95.55 | - | 96.61 | 87.14 | 84.26 |
| | DeBERTa-v3-dedicated (ours) | 99.86 | 96.00 | 99.79 | **98.57** | **99.79** | **98.48** | **98.85** | **95.78** | **94.41** |
| | DeBERTa-v3-monolithic-no-tok (ours) | 99.86 | 96.00 | 99.79 | 98.03 | - | 97.53 | 98.43 | 95.64 | 93.89 |
| | DeBERTa-v3-monolithic (ours) | **99.87** | 97.13 | **99.81** | 98.04 | - | 97.50 | 98.45 | 95.65 | 93.59 |
| es-ancora | Udify | * | * | * | 98.60 | 98.50 | 98.20 | 98.90 | 92.90 | 90.80 |
| | Trankit[large] | 99.91 | **99.39** | 99.91 | 99.06 | **99.00** | 98.85 | 99.15 | 94.77 | 93.29 |
| | Trankit[base] | 99.94 | 99.13 | 99.93 | 99.02 | 98.94 | 98.80 | 99.17 | 94.11 | 92.41 |
| | Stanza | 99.98 | 99.07 | 99.98 | 98.78 | 98.67 | 98.59 | 99.19 | 92.21 | 90.01 |
| | UDPipe | 99.97 | 98.32 | 99.95 | 98.32 | 98.13 | 98.13 | 98.48 | 88.22 | 85.10 |
| | DeBERTa-v3-dedicated (ours) | **99.99** | 99.13 | **99.99** | **99.15** | 96.32 | **98.94** | **99.58** | **95.02** | **93.50** |
| | DeBERTa-v3-monolithic-no-tok (ours) | **99.99** | 99.13 | **99.99** | 98.41 | - | 97.84 | 99.13 | 94.55 | 92.44 |
| | DeBERTa-v3-monolithic (ours) | 99.98 | 98.12 | 99.96 | 98.38 | - | 97.80 | 99.12 | 94.46 | 92.38 |
| de-gsd | Udify | * | * | * | 94.80 | 94.30 | 91.90 | 95.80 | 88.30 | 85.50 |
| | Trankit[large] | 99.68 | **96.95** | 99.68 | 96.69 | 96.53 | **94.67** | 96.88 | **91.89** | **89.67** |
| | Trankit[base] | 99.65 | 96.42 | 99.65 | 96.12 | 95.89 | 93.98 | 96.72 | 90.71 | 88.34 |
| | Stanza | 99.67 | 95.80 | 99.67 | 94.90 | 94.61 | 92.51 | 96.55 | 87.83 | 85.40 |
| | DeBERTa-v3-dedicated (ours) | **99.90** | 91.42 | **99.89** | **97.00** | **97.74** | 92.14 | **98.34** | 89.13 | 86.18 |
| | DeBERTa-v3-monolithic-no-tok (ours) | **99.90** | 91.42 | **99.89** | 96.58 | - | 81.18 | 96.77 | 88.19 | 84.63 |
| | DeBERTa-v3-monolithic (ours) | 99.87 | 96.07 | 99.85 | 96.55 | - | 81.01 | 96.76 | 88.53 | 84.95 |
| ro-rrt | Udify | * | * | * | 97.10 | 96.60 | 96.80 | 97.50 | 90.10 | 85.40 |
| | Trankit[large] | 99.60 | **98.49** | 99.60 | 97.90 | 97.35 | 97.43 | 97.98 | 93.60 | 89.50 |
| | Trankit[base] | 99.72 | 97.67 | 99.72 | 97.71 | 97.10 | 97.23 | 97.97 | 92.20 | 87.82 |
| | Stanza | **99.77** | 96.64 | **99.77** | 97.54 | 96.97 | 97.13 | 97.95 | 90.66 | 85.85 |
| | Rodna | 99.65 | 97.11 | 99.65 | **97.93** | **97.52** | **97.65** | **98.48** | 92.09 | 88.93 |
| | DeBERTa-v3-dedicated (ours) | 99.45 | 98.29 | 99.45 | 97.83 | 97.29 | 97.43 | 97.83 | 93.48 | 90.63 |
| | DeBERTa-v3-monolithic-no-tok (ours) | 99.45 | 98.29 | 99.45 | 97.33 | - | 94.03 | 97.10 | **93.73** | **90.77** |
| | DeBERTa-v3-monolithic (ours) | 99.44 | 97.44 | 99.44 | 97.38 | - | 94.12 | 97.01 | 93.71 | 90.72 |

# 4 Experiments and Results

To answer our research questions, we evaluate our proposed system variants: **DeBERTa-v3-dedicated** (language-specific adapter models with end-to-end processing), **DeBERTa-v3-monolithic** (a single unconditioned multilingual adapter model trained jointly across all treebanks), and **DeBERTa-v3-** **monolithic-no-tok** (the unconditioned multilingual model evaluated using the dedicated per-language tokenizers), against competitive open-source toolkits (Trankit, Stanza, and UDPipe, as well as specialized SOTA systems like Rodna for Romanian). To handle divergent annotation flavors that typically manifest in language-specific XPOS labels, we construct a unified target representation combining coarse UPOS tags and universal morphological features (UFeats), effectively capturing fine-grained grammatical distinctions in a language-agnostic setup.

All evaluation metrics are computed using the official CoNLL 2018 evaluation script on raw text inputs, measuring sentence segmentation (Sents.), tokenization (Tokens), word expansion (Words), morphological tagging (UPOS, XPOS, UFeats), lemmatization (Lemmas), and dependency parsing (UAS, LAS). The complete comparative results across all target treebanks are presented in Table 1. Full evaluation results for 300+ treebanks are available on the official project repository[3].

**To address RQ1 (Monolingual Backbone Efficiency)**, we evaluate the effectiveness of frozen DeBERTa-v3 representations augmented with lightweight task adapters against fully fine-tuned baselines and established pipeline systems. Across Western European treebanks, our dedicated adapter model achieves state-of-the-art syntactic and morphological accuracy. On English (`en-ewt`), DeBERTa-v3-dedicated surpasses Trankit[large] across all key parsing metrics, reaching 94.08% UAS and 92.64% LAS (+2.79% and +3.24% absolute gains over Trankit[large], respectively). Similar patterns emerge on French (`fr-gsd`) and Spanish (`es-ancora`), where our dedicated model establishes peak scores in lemmatization (98.85% on `fr-gsd` and 99.58% on `es-ancora`) and dependency parsing (94.41% LAS on `fr-gsd` and 93.50% LAS on `es-ancora`). For morphologically rich and non-Indo-European treebanks, adapter-tuned DeBERTa-v3 remains highly competitive against larger, fully fine-tuned models. On Romanian (`ro-rrt`), DeBERTa-v3-dedicated achieves 90.63% LAS, outperforming both Trankit[large] (89.50%) and specialized pipelines like Rodna (88.93%). On Arabic (`ar-padt`), our model obtains a state-of-the-art lemma accuracy of 95.96%, surpassing Trankit[large] (94.92%) and Stanza (93.27%). While Trankit[large] retains a slight edge in raw dependency parsing on Arabic (85.98% vs. 83.17% LAS) and Chinese (`zh-gsd`, 84.82% vs. 80.68% LAS), DeBERTa-v3-dedicated updates only a small fraction of parameters while consistently outperforming classic recurrent architectures like UDPipe and Stanza.

**To address RQ2 (Unconditioned Multilingual Transfer),** we analyze the performance of DeBERTa-v3-monolithic, which executes token-level classification and dependency parsing without explicit language conditioning at test time. As shown in Table 1, the monolithic adapter model demonstrates minimal syntactic degradation compared to dedicated single-language pipelines, validating the representational capacity of frozen DeBERTa backbones when paired with shared adapter layers. On Romanian (`ro-rrt`), the monolithic model achieves 90.72% LAS (and 90.77% with dedicated tokenization), slightly outperforming its dedicated counterpart (90.63%) and demonstrating that cross-lingual parameter sharing within adapters can benefit morphologically complex target languages. In Chinese (`zh-gsd`), the end-to-end monolithic model reaches 79.01% LAS compared to 80.68% for the dedicated model, whereas isolating segmentation via DeBERTa-v3-monolithic-no-tok boosts performance to 82.39% LAS, surpassing the dedicated setup due to shared structural abstractions learned across multilingual treebanks. On French (`fr-gsd`) and Spanish (`es-ancora`), the monolithic variant retains 93.59% and 92.38% LAS respectively (93.89% and 92.44% in the `no-tok` setting), incurring roughly 1% or less absolute performance loss compared to dedicated single-language setups. A notable degradation is observed in morphological feature prediction (UFeats) for German (`de-gsd`), where monolithic performance drops to 81.01% (81.18% `no-tok`) compared to 92.14% in the dedicated setup. This gap highlights the inherent challenge of resolving conflicting, language-specific morphological tagsets within a single unconditioned output space. Similarly, while unconditioned character-level lemmatization maintains strong parity with dedicated models across all Latin-script languages (e.g., 98.01% on `en-ewt` and 98.45% on `fr-gsd`), accuracy drops noticeably on non-Latin scripts such as Arabic (`ar-padt`, 74.51% vs. 95.96%) and Chinese (`zh-gsd`, 64.76% vs. 96.67%), indicating that cross-lingual character decoding without explicit script or language conditioning remains challenging. Nevertheless, for core syntactic dependency parsing, the monolithic architecture maintains strong competitive parity across all evaluated languages, establishing adapter-based tuning as a scalable mechanism for unified, unconditioned Universal Dependencies parsing.

[3] https://github.com/racai-ai/borg-nlp/RESULTS.md

**Unconditioned Cross-Lingual Code-Switching.** To qualitatively evaluate the implicit routing capabilities of our unconditioned monolithic adapter model, we processed a synthetic multilingual sentence featuring code-switching across French, German, and Romanian: *“C’est ein exemplu très simple.”* While illustrative, this case study demonstrates the overarching vision and ideal use-case for an unconditioned monolithic model capable of zero-shot cross-lingual parsing. Regarding morphological consistency across treebank flavors, a phenomenon similar to the German UFeats drop occurs when incorporating all available Romanian UD treebanks: training on the full ensemble leads to a visible drop in UFeats accuracy. Crucially, when replacing the ensemble with solely `ro-rrt` alongside the other multilingual treebanks, no such performance drop is observed. This empirical contrast strongly suggests an underlying annotation inconsistency in morphological features (UFeats) across different Romanian treebank flavors, despite their shared adherence to the Universal Dependencies guidelines. As shown in the output CoNLL-U annotations (Figure 5), the monolithic network successfully builds a syntactically coherent dependency structure without explicit language markers at test time. The parser establishes the Romanian noun *“exemplu”* as the root governor, correctly linking the French subject *“C’est”* (`nsubj`), the German article *“ein”* (`det`), and the French adjectival phrase *“très simple”* (`amod` and `advmod`). Because inference is entirely unconditioned, the MWT module treats *“C’est”* as a single pronominal token rather than triggering language-specific expansion, yet downstream dependency tree integrity is fully preserved.

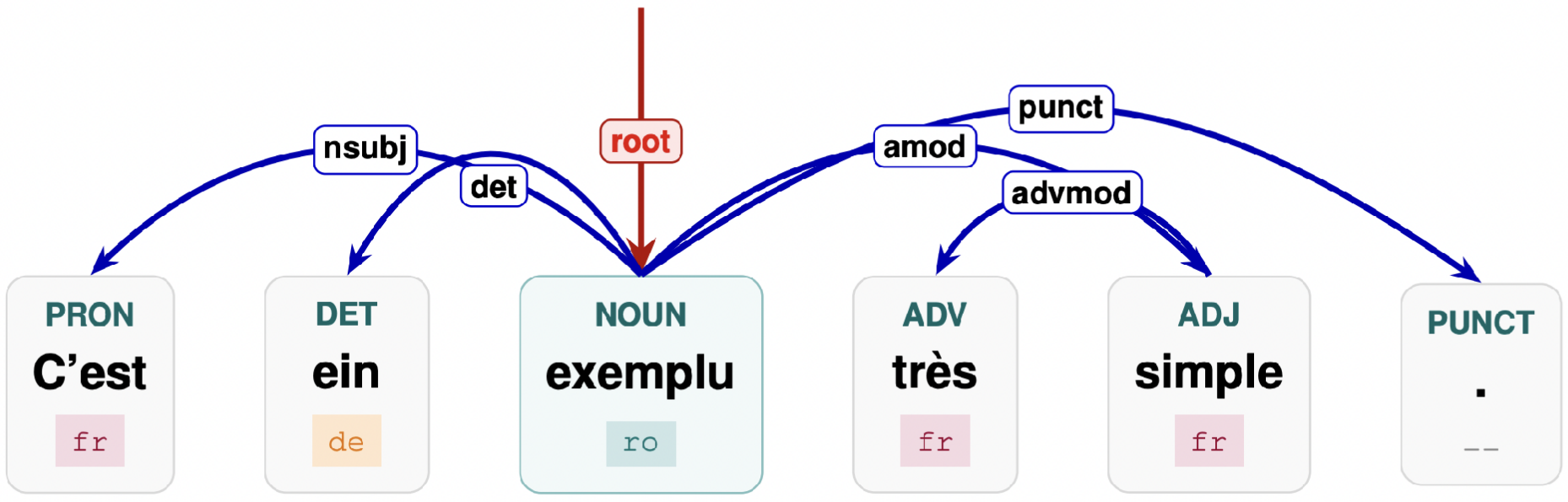

Figure 5: Universal Dependencies parse tree generated by our monolithic unconditioned DeBERTa-v3 model on a synthetic code-switching sentence.

# 5 Conclusions and Future Work

In this work, we presented an unconditioned, monolithic DeBERTa-v3 network integrated with a character-level sequence-to-sequence lemmatizer for cross-lingual dependency parsing. By removing language-specific flags and conditioning parameters, our architecture demonstrates robust end-to-end multi-task learning across typologically diverse treebanks. The primary conclusions and insights drawn from our framework are summarized below:

1. **Monolithic Efficiency and Compact Footprint**: The primary advantage of consolidated, single model architectures lies in their substantially reduced memory and disk footprint during both training and inference. By unifying multi-task predictors into a single backbone, our approach eliminates the storage, loading, and memory overhead associated with running multiple language- or task-specific adapter checkpoints in production.
2. **Implicit Language Identification**: Operating without language conditioning or explicit task flags forces the model to learn zero-shot implicit language detection directly from sub-word and character level contextual embeddings. This enables seamless end-to-end processing of diverse input streams without requiring a separate front-end language identification (LID) pipeline.

3. **Robust Macro-Level Code-Switching**: As demonstrated by our qualitative evaluations, the model effectively parses multi-lingual sentences and maintains structurally consistent Universal Dependency trees across clause-level language transitions (e.g., French, German, and Romanian) without losing root governance or syntactic cohesion.
4. **Challenges in Micro-Code-Switching**: While macro-level sentence transitions are handled gracefully, fine-grained micro-code-switching, such as intra-word language blending or language-specific Multi-Word Token (MWT) expansions (e.g., resolving “*C’est*” into “*Ce*” + “*est*”), remains a notable challenge. While promising as a zero-shot emergent capability, full resolution of micro-level morphological expansions without language cues requires further investigation.

Future work will explore decoder-side injection strategies for the neural lemmatizer and dedicated subword alignment mechanisms to refine micro-level MWT expansion in dense code-switching scenarios.

## Acknowledgements

This work was carried out partially within the "Large Language Models for the European Union (LLMs4EU)", project no. 101198470, call DIGITAL-2024-AI-B-06-LANGUAGE, funded by the European Union. Also, this work was partially supported by a grant of the Ministry of Research, Innovation and Digititalization - UEFISCDI, project number PN-IV-P8-8.2-EUD-2025-0061, within PNCDI IV. This research was in part co-funded by the NATO Science for Peace and Security Programme under grant id. G8648. This work was supported by a grant of the Ministry of Education and Research, CCCDI - UEFISCDI, project number PN-IV-P8-8.2-NATO-SPS-2025-0005, within PNCDI IV. This work was in part supported by a grant of the Ministry of Education and Research, CCCDI – UEFISCDI, project number PN-IV-PCB-RO-MD-2024-0142, within PNCDI IV. This research was partially funded by the European Union’s Horizon Europe research and innovation programme under grant agreement No 101287401 (Incognito Justice). Views and opinions expressed are however those of the author(s) only and do not necessarily reflect those of the European Union or the European Commission. Neither the European Union nor the granting authority can be held responsible for them.